%% file: main.tex
\documentclass[lettersize,journal]{IEEEtran}
\usepackage{amsmath,amsfonts}
\usepackage{algorithmic}
\usepackage{algorithm}
\usepackage{array}
\usepackage[caption=false,font=normalsize,labelfont=sf,textfont=sf]{subfig}
\usepackage{textcomp}
\usepackage{stfloats}
\usepackage{url}
\usepackage{hyperref}
\usepackage{verbatim}
\usepackage{graphicx}
\usepackage{cite}
\usepackage{xcolor}
\usepackage[normalem]{ulem}
\usepackage{booktabs}

\definecolor{gabrielegreen}{RGB}{0,150,80}

\definecolor{fanyiblue}{RGB}{50,90,200}

\begin{document}

\title{A Crane-Suspended Endpoint Robot for Stabilized Bimanual Physical Interaction}

\author{Fanyi Kong, Gabriele Ribolla, Manuel Catalano, Giorgio Grioli, Francesca Negrello, Antonio Bicchi
\thanks{Fanyi Kong was with the Centro di Ricerca “E. Piaggio,” University of Pisa, Pisa, Italy. He is now with the Automation and Control Institute (ACIN), TU Wien, Vienna, Austria (e-mail:kong.fanyi95@gmail.com).}
\thanks{Gabriele Ribolla, Manuel Catalano, and Francesca Negrello are with the Physical AI Technologies For Human Robot CoEvolution, Istituto Italiano di Tecnologia, via Morego, 30, 16163 Genova, Italia and  Dipartimento di Ingegneria Gestionale, dell’Informazione e della Produzione, Universit\`a di Bergamo, Bergamo, Italia (e-mail: ribollagabriele@gmail.com; manuel.catalano@iit.it; francesca.negrello@iit.it).}
\thanks{Giorgio Grioli and Antonio Bicchi are with the research center E. Piaggio, Department of Information Engineering, University of Pisa,
56122 Pisa, Italy, and also with SoftRobotics for Human Cooperation and
Rehabilitation, Istituto Italiano di Tecnologia, 16163 Genova, Italy (e-mail:
giorgio.grioli@unipi.it; antonio.bicchi@unipi.it).}
}



\maketitle

\begin{abstract}
Industrial cranes provide large workspaces and high load capacity, but they offer limited capability for dexterous endpoint interaction. This paper presents a crane-suspended aerial manipulation system that combines an industrial crane, a multirotor stabilization module, and a compliant humanoid upper body. The crane provides global positioning and load support, the multirotor damps cable oscillations and regulates the endpoint attitude, and the humanoid upper body performs sensing and bimanual manipulation. 
A platform-specific model on $\mathbb S^2\times SO(3)$ is used to account for the configuration-dependent center of mass and inertia of the endpoint robot. Based on onboard sensing, an EKF reconstructs the cable and body states, and a stabilizing controller generates thrust and body-moment commands compatible with the standard multirotor.
The system is evaluated on a full-scale prototype with a Fassi M20 crane. Experiments show oscillation attenuation, attitude regulation, steady-state tracking of a fixed inclined reference, and four qualitative teleoperated manipulation demonstrations involving object handling, constrained extraction and insertion, and bimanual operations.
\end{abstract}


\input{section/1_introduction}

\input{section/2_design_principle}

\input{section/3_composition}
\input{section/4_model}
\input{section/5_state_estimation}
\input{section/6_control}
\input{section/7_experiment}
\input{section/8_conclusion}

\section*{Acknowledgments}
The authors gratefully acknowledge FASSI S.p.A. for its support in the experimental development and validation activities of this work. They also acknowledge the JOiiNT LAB, a joint initiative of the Istituto Italiano di Tecnologia and the Consorzio Intellimech, promoted by Confindustria Bergamo, Kilometro Rosso, and the University of Bergamo, for supporting the research activities underlying this work.


\bibliographystyle{IEEEtran}
\bibliography{IEEEexample}


 




\begin{IEEEbiography}[{\fbox{\parbox[c][1.25in][c]{1in}{\centering Photo}}}
]{Fanyi Kong}
This is a placeholder for the personal profile.
\end{IEEEbiography}
\begin{IEEEbiography}[{\fbox{\parbox[c][1.25in][c]{1in}{\centering Photo}}}
]{Gabriele Ribolla}
This is a placeholder for the personal profile.
\end{IEEEbiography}
\begin{IEEEbiography}[{\fbox{\parbox[c][1.25in][c]{1in}{\centering Photo}}}
]{Manuel Catalano}
This is a placeholder for the personal profile.
\end{IEEEbiography}
\begin{IEEEbiography}[{\fbox{\parbox[c][1.25in][c]{1in}{\centering Photo}}}
]{Giorgio Grioli}
This is a placeholder for the personal profile.
\end{IEEEbiography}
\begin{IEEEbiography}[{\fbox{\parbox[c][1.25in][c]{1in}{\centering Photo}}}
]{Francesca Negrello}
This is a placeholder for the personal profile.
\end{IEEEbiography}
\begin{IEEEbiography}[{\fbox{\parbox[c][1.25in][c]{1in}{\centering Photo}}}
]{Antonio Bicchi}
This is a placeholder for the personal profile.
\end{IEEEbiography}


\end{document}

%% file: section/1_introduction.tex
\section{Introduction}
In the modern industrial landscape, heavy-duty cranes remain the backbone of logistics, transportation, and construction. Their primary utility lies in the load capacity and operational reach, which allow them to efficiently handle heavy materials over vast workspaces.

Traditionally, state-of-the-art industrial crane applications have focused on automated path planning and anti-swing control \cite{10274672} to improve the efficiency of point-to-point transport. However, cranes are fundamentally limited when it comes to the last-yard problem, i.e., the precise positioning and dexterous manipulation required for tasks such as hooking a payload, assembly, or interacting with a structure where contact forces must be regulated. 
In the current paradigm, these operations are highly dependent on human workers who physically enter close proximity to suspended loads. 
This not only poses significant safety risks but also limits operational efficiency.

\begin{figure}[htbp]
    \centering
    \includegraphics[width=1.0\linewidth]{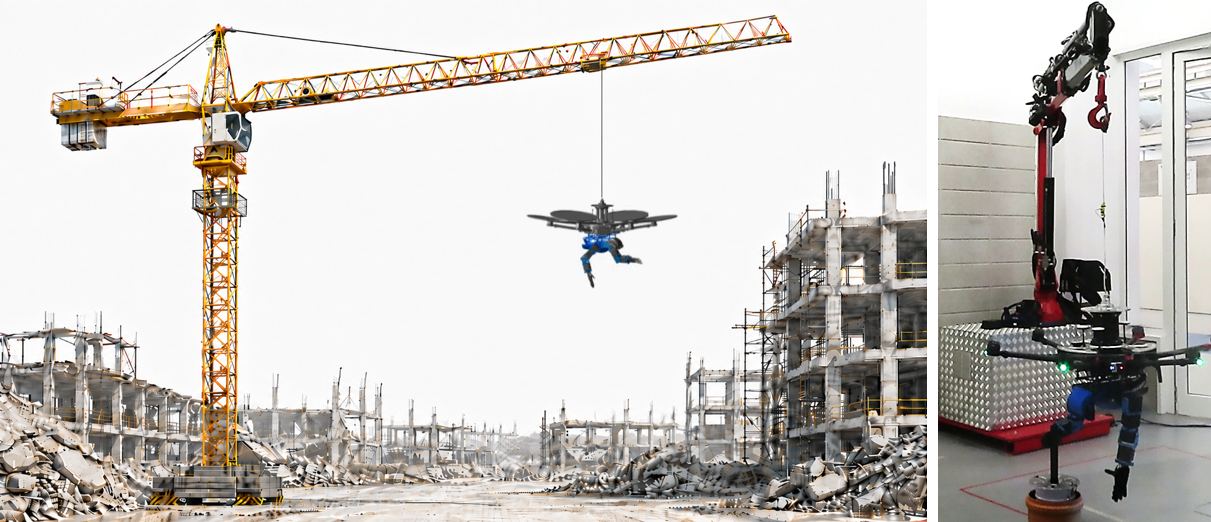}
    \caption{Concept and physical prototype of the proposed crane-suspended aerial manipulation system. 
    The crane provides large-scale positioning and load support, the multirotor actively stabilizes the suspended endpoint robot, and the humanoid upper body provides sensing and dexterous physical interaction at the task site.}
    \label{fig:system}
\end{figure}

To bridge the gap between heavy-duty transport and dexterous manipulation, we propose a crane-suspended aerial manipulation system, as shown in Fig.~\ref{fig:system}. 
By integrating a robotic platform equipped with multirotor propulsion near the cable end-point, we transform a passive suspension into an active, intelligent agent. 
This system is designed to perform complex interactions, such as contact-based maintenance, while the crane provides the primary lifting force.

The main contributions of this work are summarized as follows:

\begin{itemize}

\item A crane-suspended endpoint-robot architecture that combines industrial-crane load support, multirotor-based local stabilization, and a compliant humanoid upper body for bimanual physical interaction.

\item A platform-specific modeling, estimation, and stabilization pipeline for the suspended endpoint robot. The implementation accounts for configuration-dependent center-of-mass and inertia variations, reconstructs the cable and body states using onboard sensing, and generates thrust and body-moment commands compatible with the standard multirotor.

\item Full-scale experimental evaluation with a Fassi M20 crane, including quantitative stabilization tests under disturbance, crane motion, and a fixed nonzero reference, together with four qualitative teleoperated manipulation demonstrations.

\end{itemize}

%% file: section/2_design_principle.tex
\section{Related Work}
Cranes are widely used in industrial and field operations where heavy objects must be transported over large workspaces, including logistics, construction, offshore operation, infrastructure maintenance, and disaster response. They provide a simple and effective solution for load support and long-range positioning. However, the task is often not completed once the payload reaches the target region. 
Local endpoint interaction, such as alignment, hooking or unhooking, inspection, tool manipulation, or contact with unknown structures, may still require workers to approach suspended loads, elevated structures, or hazardous environments, as in offshore lifting \cite{REN2021110886}, high-voltage maintenance \cite{9728609}, and infrastructure inspection \cite{app13042304}.
This motivates robotic solutions that preserve crane-scale access while reducing the need for close-range human intervention.

A first line of related work combines cranes with robotic manipulation. Crane-robot collaborative systems have been investigated for transportation and manipulation tasks \cite{rosales2026robot}, where the crane provides large-scale motion or load support and a robot contributes local manipulation capability. Another large-workspace solution is provided by cable-driven parallel robots, which coordinate multiple cables for applications such as concrete 3D printing, assembly, and servicing of large structures \cite{doi:10.1155/2014/823028}. However, these systems generally require fixed infrastructure, such as towers, buildings, or multiple anchor points, which limits portability in temporary or unstructured environments. Single-wire suspended manipulators are more deployable and preserve the load-bearing capability of the crane \cite{Arai_Matsumura_Yoshimura_Osumi_1999}, but their endpoint motion is strongly affected by pendulum-like oscillations induced by crane motion, wind, and contact forces.

In parallel, aerial manipulation has emerged as a mobile solution for physical interaction in hard-to-access locations \cite{ruggiero2018aerial}. Multirotor platforms equipped with robotic arms have been demonstrated for inspection, maintenance, valve operation, crop harvesting, and human-robot interaction tasks \cite{8435987,aerones,AERIALCORE,8059875,7759258,9353246}. Nevertheless, free-flying aerial manipulators remain fundamentally constrained by payload capacity, endurance, and contact stability \cite{ollero2021past}. The aerial platform must generate all lift through onboard propulsion, so manipulator mass and interaction loads directly reduce flight time and payload margin. Maintaining stable contact is also challenging because the floating base is sensitive to external disturbances and actuator limits \cite{BONYANKHAMSEH2018221}.

Long-reach aerial manipulation partially addresses collision risk and reachability by suspending a tool or end-effector from a UAV through passive links. Such systems have been demonstrated for pipeline inspection, sensor installation, power-line inspection, and maintenance tasks \cite{8593940,9088973,9469805,ollero2024aerialcoreaipoweredaerialrobots}. By separating the UAV from the contact location, they reduce the risk of direct collision between the aerial platform and the environment. However, the UAV still carries the suspended device and provides continuous lift, which restricts payload, endurance, and the magnitude of feasible interaction forces.

Cable-suspended aerial manipulation combines mechanical support with propulsion-based stabilization. In this architecture, the cable supports most of the weight, while onboard propulsion is used for oscillation damping and local pose regulation \cite{8793592,10486907}. A critical challenge is the suppression of pendulum-like motion. Existing approaches use either internal robotic motion, such as reactionless arm configurations \cite{lampariello2006reactionless}, redundancy-based reaction-force reduction\cite{osumi2006control}, actuated probes\cite{schlott2012decoupling}, moving masses\cite{kim2018oscillation}, or manipulator-motion-based damping \cite{d2024model}, or additional actuation at the suspended body or suspension system, such as ducted fans \cite{miyazaki2020wire,miyazaki2019long}, omnidirectional thrusters\cite{sarkisov2020optimal}, or actuated winches \cite{sarkisov2023hierarchical}. While richer actuation can improve wrench-generation capability, it also increases mechanical complexity and may complicate deployment.

This work targets full-scale crane-supported endpoint manipulation. The proposed system uses an industrial crane for load support and global positioning, a standard multirotor for local oscillation damping and attitude regulation, and a compliant humanoid upper body for sensing and bimanual physical interaction. 
The resulting architecture combines the payload capacity and deployability of crane-supported systems with active local stabilization and bimanual endpoint interaction.




%% file: section/3_composition.tex
\section{System Composition}\label{sec:system_composition}

\begin{figure}[h]
    \centering
    \includegraphics[width=1.0\linewidth]{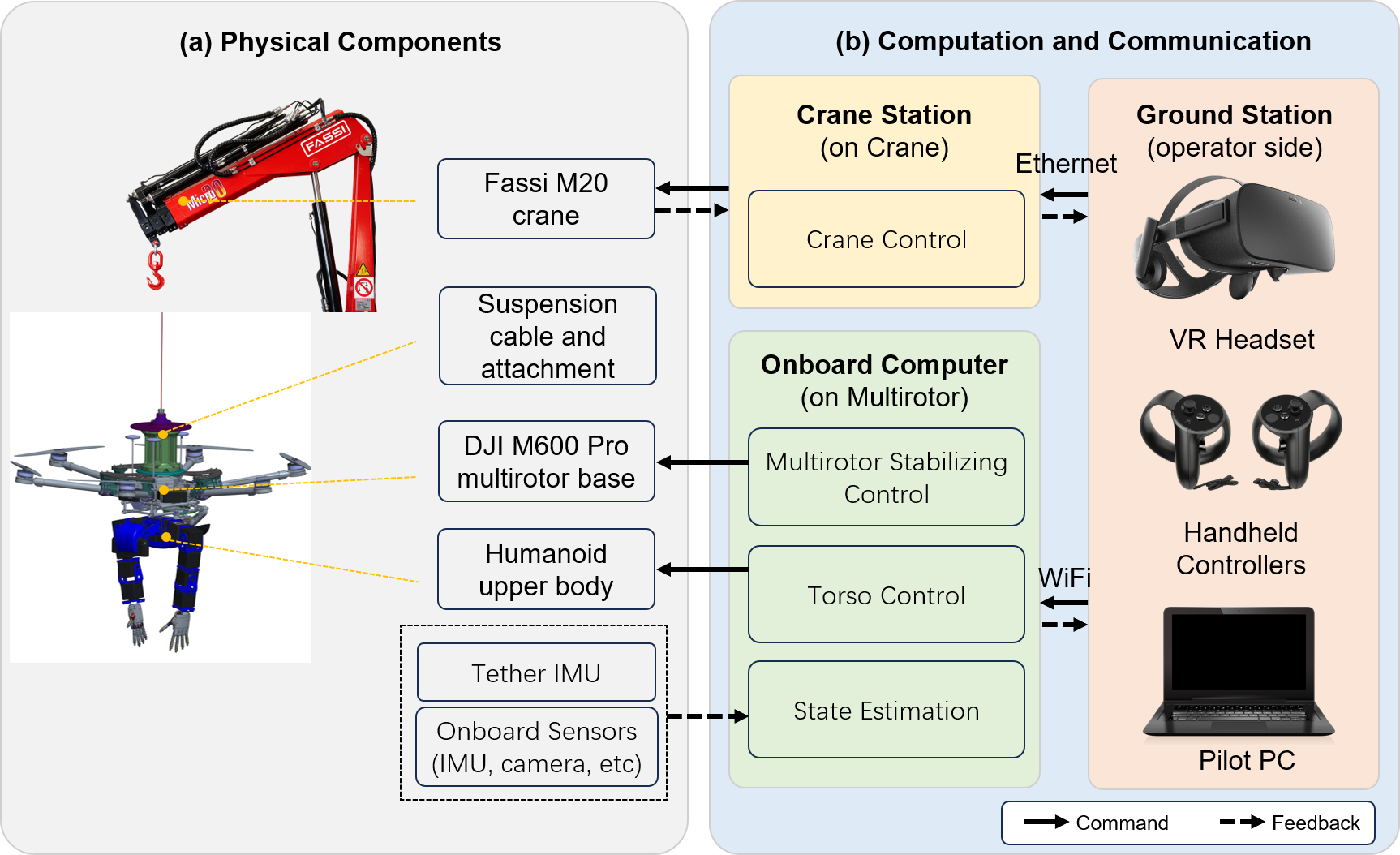}
    \caption{System composition of the proposed crane-suspended aerial manipulation platform. (a) Physical components, including the Fassi M20 crane, suspension cable and attachment, DJI M600 Pro multirotor base, humanoid upper body, and sensing modules. (b) Computation and communication architecture among the crane station, onboard computer, and ground station. Solid arrows denote command signals, while dashed arrows denote feedback signals.}
    \label{fig:system_composition}
\end{figure}

The proposed system is inspired by suspended aerial manipulation platforms \cite{10486907,9981910} and extends this architecture toward crane-supported operation. As shown in Fig.~\ref{fig:system_composition}, it consists of four main subsystems: a crane carrier, a suspension cable and mechanical interface, a multirotor aerial base, and a humanoid manipulation unit. The design follows a modular principle: instead of developing a dedicated crane robot, the system integrates a commercial crane, a standard multirotor, and a humanoid upper-body module based on existing robotic upper-body designs \cite{8897094}. This separation improves deployability and allows the carrier, suspension, aerial actuation, and manipulation functions to be implemented and evaluated separately.

\subsection{Crane Carrier}

The carrier is a Fassi M20 crane used for large-scale positioning and load support. It moves the cable suspension point toward the task region and supports the gravitational load of the suspended endpoint robot. As a result, the multirotor is not required to generate the full lift force of the system and can instead be used mainly for local dynamic regulation. In the modeling and control sections, the crane hook is treated as the suspension point. Depending on the experiment, this point is considered fixed, slowly moving, or commanded by the operator.

\subsection{Suspension Cable and Mechanical Interface}
The endpoint robot is connected to the crane hook through a single lightweight, high-strength, low-stretch suspension cable. The cable is attached to a custom mechanical interface mounted above the aerial base, which transmits the main vertical load and defines the cable attachment point with respect to the endpoint body frame. The interface has an approximately cylindrical, axisymmetric layout and is fabricated from custom aluminum parts and 3D-printed components. Its top side includes a yaw-rotating swivel with a transverse pin, around which the cable is routed and secured, allowing the suspended robot to rotate about the vertical axis without twisting the cable. At the bottom, a three-lobed radial structure connects to the six arms of the hexarotor through six printed mounting brackets, two on each lobe. This arrangement distributes the suspended load symmetrically across the aerial base. A tether-mounted IMU provides cable-orientation measurements for state estimation.

\subsection{Multirotor Aerial Base}

The aerial base is a DJI Matrice 600 Pro hexarotor used as the local actuation module. Since the crane supports most of the system weight, the multirotor primarily provides oscillation damping, attitude regulation, and rejection of disturbances induced by crane motion, upper-body motion, and contact. The use of a standard commercial hexarotor simplifies hardware integration and retains the reliability of an existing low-level flight controller.

\subsection{Humanoid Manipulation Unit}

The manipulation unit is a functionally anthropomorphic upper body designed for safe physical interaction and teleoperation \cite{8897094}. It includes two anthropomorphic arms, two soft underactuated hands, and a movable head with a binocular camera. The arms and hands provide bimanual manipulation, while the head provides visual feedback and viewpoint adjustment for the operator. Compliance in the arms, hands, and head improves interaction safety and robustness against accidental contact, which is important for operation in unstructured environments.

\subsection{Computation and Communication}

The system does not rely on external motion-capture infrastructure. Instead, endpoint state estimation uses onboard sensing and the tether-mounted IMU. The computation architecture is organized around three nodes: an onboard computer on the endpoint robot, a crane station PC, and a ground station. The onboard computer runs the ROS-based estimation, control, communication, and command-distribution modules for the multirotor, arms, hands, and head. The crane station interfaces with the Fassi M20 embeded controller and sends crane motion commands. The ground station hosts the VR teleoperation interface and receives visual and state feedback.

Communication between the ground station and crane station is implemented through Ethernet, whereas communication with the onboard computer of the endpoint robot uses a wireless link. In teleoperated experiments, the operator commands crane motion at the global scale and endpoint manipulation at the local scale. This architecture preserves the functional separation between crane-scale positioning, multirotor-based stabilization, and humanoid physical interaction.

%% file: section/4_model.tex
\section{Modeling}
\label{sec:modeling}

This section introduces the platform-specific model used for state estimation and suspended-body control. The crane is treated as a slow positioning subsystem that determines the cable suspension point, while the endpoint robot is modeled as a cable-constrained rigid body actuated by the standard multirotor.
\begin{figure}[h]
\centering
\includegraphics[width=0.5\linewidth, trim={0 20 0 40},clip]{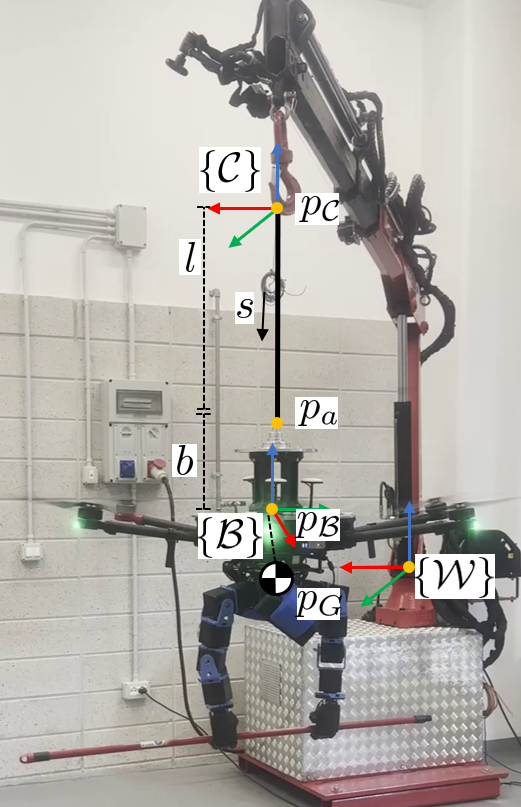}
\caption{Kinematic representation of the crane-suspended endpoint robot. The cable direction $s$ points from the crane $p_{\mathcal C}$ to the attachment point $p_a$. 
The body frame ${\mathcal B}$ is located at $p_{\mathcal B}$, and $p_G$ denotes the configuration-dependent center of mass of the endpoint robot.}
\label{fig:model}
\end{figure}

We define three reference frames as shown in Fig.~\ref{fig:model}. The inertial frame $\{\mathcal{W}\}$ is attached to the world. The frame $\{\mathcal{C}\}$ is attached to the crane hook, where the cable is anchored. The body frame $\{\mathcal{B}\}$ is attached to the aerial base of the endpoint robot. 
Let $p_{\mathcal{C}}\in\mathbb{R}^3$ denote the crane-tip position, $R\in SO(3)$ the attitude of $\{\mathcal{B}\}$ with respect to $\{\mathcal{W}\}$, and $s\in\mathbb{S}^2$ the cable direction, pointing from the crane to the robot. The humanoid upper-body configuration is denoted by $ q_{ub} = \begin{bmatrix}
        q_{la}& q_{ra} & q_h
    \end{bmatrix}
    \in \mathbb{R}^{12}$, where $q_{la},q_{ra}\in\mathbb{R}^{5}$ are the left- and right-arm joint variables, and $q_h\in\mathbb{R}^{2}$ denotes the head variables. Its effect on the suspended-body model is represented through the configuration-dependent center-of-mass offset $c(q_{ub})\in\mathbb{R}^3$ and inertia matrix $I(q_{ub})$.

\subsection{Kinematic Model}

Following~\cite{25jlFrontiers}, the hydraulic crane is represented by an equivalent open-chain articulated mechanism, with the piston kinematics mapped to equivalent crane joint variables $q_{\mathcal C}\in\mathbb R^{n_c}$, where $n_c=3$ for the current system. The crane forward kinematics define the suspension-point position as
\begin{equation}
p_{\mathcal C}=F_{\mathcal C}(q_{\mathcal C}).
\label{eq}
\end{equation}

The endpoint robot is connected to the hook through a single taut cable of length $l$. Let $p_a$ denote the cable attachment point, $p_{\mathcal B}$ the body-frame origin, and $p_G$ the center of mass of the endpoint robot. Their positions are
\begin{subequations}
    \begin{equation}
    p_a = p_{\mathcal{C}} + l s,
    \label{eq:pa}
\end{equation}
\begin{equation}
    p_{\mathcal{B}}
    =
    p_a - R b e_3
    =
    p_{\mathcal{C}} + l s - R b e_3,
    \label{eq:pB}
\end{equation}
\begin{equation}
    p_G
    =
    p_{\mathcal{B}} + R c(q_{ub})
    =
    p_{\mathcal{C}} + l s + Rr(q_{ub}),
    \label{eq:pG}
\end{equation} \label{eq:kinematics}
\end{subequations}
where
\begin{equation}
    r(q_{ub}) = c(q_{ub}) - b e_3 .
\end{equation}
Here, $b\in\mathbb R_{>0}$ is the distance from $p_{\mathcal B}$ to $p_a$ along the body $z$-axis, and $e_3=[0~0~1]^T$.

The cable and attitude kinematics are
\begin{equation}
\dot s=\omega_s\times s,
\qquad
\dot R=R\widehat{\Omega},
\label{eq}
\end{equation}
where $\omega_s$ is the cable angular velocity expressed in $\{\mathcal{W}\}$, $\Omega$ is the body angular velocity expressed in $\{\mathcal B\}$, and $\widehat{(\cdot)}$ denotes the hat map. Since $s$ is a unit vector, only the component of $\omega_s$ orthogonal to $s$ is physically relevant.

From~\eqref{eq:kinematics}, the velocities of the body-frame origin and the center of mass are
\begin{subequations}
    \begin{equation}
    \dot p_{\mathcal{B}}
    =
    \dot p_{\mathcal{C}}
    - l\widehat{s}\omega_s
    +
    R\widehat{b e_3}\Omega ,
    \label{eq:pB_dot}
\end{equation}
\begin{equation}
    \dot p_G
    =
    \dot p_{\mathcal{C}}
    - l\widehat{s}\omega_s
    -
    R\widehat{r}\Omega
    +
    R\dot r .
    \label{eq:pG_dot_general}
\end{equation}
\end{subequations}

\subsection{Dynamic Model}

The full hydraulic-crane dynamics include articulated-link dynamics, piston kinematics, hydraulic actuation, and servo-valve dynamics~\cite{25jlFrontiers}. In this work, the crane is used as a low-bandwidth positioning subsystem, and its tip motion is treated as a prescribed or operator-commanded suspension-point motion. Fast oscillation damping and local attitude regulation are assigned to the multirotor.

The suspended-body model assumes a taut, inextensible, and massless cable. Cable mass, flexibility, and damping are not included in the nominal dynamics and are treated as disturbances. Let $m$ be the total mass of the endpoint robot, including the multirotor and humanoid upper body. The upper-body configuration affects the nominal model through $r(q_{ub})$ and $I(q_{ub})$.
These quantities are updated online from the current upper-body configuration. Their time derivatives are neglected, considering that the upper-body motion is sufficiently slow over the control interval.
The center-of-mass velocity used in the nominal dynamics is therefore
\begin{equation}
\dot p_G
=
\dot p_{\mathcal C}
-l\widehat{s}\omega_s
-R\widehat r\Omega .
\label{eq:pG_dot}
\end{equation}

Define the generalized velocity $\nu$ for the generalized coordinate $q_{\mathcal B}$, where
\begin{equation}
\nu=
\begin{bmatrix}
\omega_s\\
\Omega
\end{bmatrix},
\qquad
q_{\mathcal B}=(s,R).
\end{equation}
The platform-specific suspended-body dynamics used for control are written as
\begin{equation}
B(q_{\mathcal B})\dot\nu
+
C(q_{\mathcal B},\nu)\nu
+
G(q_{\mathcal B})
=
A(q_{\mathcal B})u
+
\bar d ,
\label{eq:geom_dynamics}
\end{equation}
with
\begin{equation}
u=
\begin{bmatrix}
T\\
M
\end{bmatrix}.
\label{eq:input}
\end{equation}
Here, $T$ is the thrust magnitude generated by the multirotor along the body $z$-axis, and $M\in\mathbb R^3$ is the body moment. The matrices $B$, $C\nu$, $G$, and $A$ are obtained from the Lagrangian dynamics. The disturbance term $\bar d$ collects unmodeled effects, including cable mass and flexibility, aerodynamic effects, contact-induced disturbances, neglected upper-body-rate effects, and residual inertial effects induced by crane-tip motion.

Although $\omega_s$ is represented as a three-dimensional vector, the cable direction has only two independent degrees of freedom. Accordingly, cable-direction errors and commands are projected onto the tangent space $T_s\mathbb S^2$ in the controller.

%% file: section/5_state_estimation.tex
\section{State Estimation}
\label{sec:state_estimation}

The system uses two independent estimation functions. The crane-side observer associated with the Cartesian crane controller estimates hydraulic-piston equilibrium states from crane-joint measurements, as described in~\cite{25jlFrontiers}, and is used within the crane-control subsystem. The suspended endpoint robot instead uses an independent EKF based on onboard multirotor sensors and a tether-mounted IMU, without relying on external motion-capture infrastructure. The endpoint EKF does not explicitly use the crane-tip position, velocity, or acceleration as inputs; residual effects induced by crane-tip motion are treated as process-model uncertainty.

\subsection{Minimum Representation}

The suspended-body controller is formulated on $\mathbb{S}^2\times SO(3)$, but the EKF uses a local minimum representation matched to the available measurements:
\begin{equation}
    q_r =
    \begin{bmatrix}
        \eta\\
        \Phi
    \end{bmatrix}
    =
    \begin{bmatrix}
        \alpha & \beta & \phi & \theta & \psi
    \end{bmatrix}^T ,
    \label{eq:minimum_state}
\end{equation}
where $\eta=[\alpha~\beta]^T$ parameterizes the cable direction and $\Phi=[\phi~\theta~\psi]^T$ are the Euler angles describing the body attitude with respect to $\{\mathcal{W}\}$.
The geometric variables supplied to the controller are reconstructed as
\begin{equation}
    \hat s=s(\eta),
    \qquad
    \hat R=R(\Phi),
    \qquad
    \hat\Omega=W(\Phi)\dot{\Phi},
\end{equation}
and
\begin{equation}
    \hat{\dot s}=J_s(\eta)\dot{\eta},
    \qquad
    \hat\omega_s=\hat s\times\hat{\dot s}.
\end{equation}

\subsection{Estimator Formulation}
The estimator state and measurement vectors are
\begin{equation}
x =
\begin{bmatrix}
q_r^T &
\dot q_r^T
\end{bmatrix}^T
\in \mathbb{R}^{10},
\qquad
y =
\begin{bmatrix}
\Phi^T &
\Omega^T &
\eta^T
\end{bmatrix}^T
\in\mathbb{R}^{8}.
\label{eq}
\end{equation}

The attitude $\Phi$ and body angular velocity $\Omega$ are obtained from the multirotor onboard sensors. The cable-angle measurement $\eta$ is obtained from the tether-mounted IMU.


The process model uses the commanded thrust magnitude and body moment generated by the suspended-body controller, rather than direct force or moment measurements. Discrepancies between commanded and realized actuation are handled through the process-noise covariance. After each EKF update, the estimated variables are mapped back to $\mathbb S^2\times SO(3)$ to provide $\hat s$, $\hat R$, $\hat\omega_s$, and $\hat\Omega$ to the controller.

%% file: section/6_control.tex
\section{Control}
\label{sec:control}

The control architecture is organized into two main layers. The crane controller regulates the suspension point $p_{\mathcal{C}}$  for global positioning, while the multirotor controller regulates the cable direction and endpoint attitude for local stabilization. The humanoid upper body is controlled as a teleoperated interaction module.

\subsection{Crane Cartesian Control}

The crane controller follows the closed-loop inverse-kinematics (CLIK) Cartesian boom-tip control structure introduced for remote crane operation in~\cite{25jlFrontiers}. Given a desired boom-tip velocity $\dot p_{\mathcal C,d}$, the desired boom-tip position $p_{\mathcal C,d}$ is obtained by integration. The desired crane-joint velocity is computed as
\begin{equation}
\dot q_{\mathcal C,d}
=
J_{\mathcal C}^{\dagger}(q_{\mathcal C})
\left[
\dot p_{\mathcal C,d}
+
K_{\mathcal C}
\left(
p_{\mathcal C,d}-p_{\mathcal C}
\right)
\right],
\label{eq:crane_clik}
\end{equation}
where $K_{\mathcal C}$ is a positive definite proportional gain matrix, $J^\dagger_{\mathcal C}(q_{\mathcal C})$ is the Moore--Penrose pseudoinverse of crane-tip Jacobian.
The resulting joint references are converted into hydraulic commands by the crane station controller, using the actuator compensation and observer-based implementation described in~\cite{25jlFrontiers}. The crane gains are selected conservatively because of the limited bandwidth and delay of the hydraulic actuation system.



\subsection{Suspended-Body Control}\label{sec:suspended_body_control}

The suspended-body controller is formulated on $\mathbb{S}^2\times SO(3)$. It uses the estimated state
\begin{equation}
    \hat q_{\mathcal{B}}=(\hat s,\hat R),
    \qquad
    \hat\nu=
    \begin{bmatrix}
        \hat\omega_s\\
        \hat\Omega
    \end{bmatrix},
\end{equation}
where the hats are omitted below for readability.

The nominal dynamics in~\eqref{eq:geom_dynamics} are partitioned as
\begin{equation}
    \begin{bmatrix}
        B_{ss} & B_{sR}\\
        B_{Rs} & B_{RR}
    \end{bmatrix}
    \begin{bmatrix}
        \dot\omega_s\\
        \dot\Omega
    \end{bmatrix}
    +
    \begin{bmatrix}
        h_s\\
        h_R
    \end{bmatrix}
    =
    A(q_{\mathcal{B}})u ,
    \label{eq:partitioned_dynamics}
\end{equation}
where $h=C(q_{\mathcal{B}},\nu)\nu+G(q_{\mathcal{B}})$.

\paragraph{Cable-direction regulation}
The desired cable direction is denoted by $s_d\in\mathbb{S}^2$ and the cable-direction and the angular-velocity errors are
\begin{equation}
    e_s = s \times s_d ,
    \qquad
    e_{\omega_s}
    =
    \omega_{s,d}-\omega_s .
\end{equation}
The desired cable angular acceleration is defined as
\begin{equation}
    \dot\omega_{s,d}^{\ast}
    =
    \dot\omega_{s,d}
    +
    k_s e_s
    +
    k_{\omega_s} e_{\omega_s},
    \label{eq:desired_cable_acc}
\end{equation}
with $k_s,k_{\omega_s}>0$.
Using the cable-direction rows of~\eqref{eq:partitioned_dynamics}, the generalized cable-direction command is
\begin{equation}
    u_s
    =
    B_{ss}\dot\omega_{s,d}^{\ast}
    +
    B_{sR}\dot\Omega_d
    +
    h_s .
    \label{eq:us}
\end{equation}
The corresponding transverse force command is obtained from the cable geometry as
\begin{equation}
    f_\perp
    =
    -\frac{1}{l}\widehat{s}u_s .
    \label{eq:f_perp}
\end{equation}

A collinear multirotor can only generate thrust along $b_3=Re_3$. Let
\begin{equation}
P_s=I_3-ss^T,
\qquad
b_{3,\perp}=P_s b_3
\end{equation}
be the projection of the thrust direction onto the cable tangent space. The thrust magnitude is computed by the least-squares projection
\begin{equation}
T
=
\frac{f_\perp^T b_{3,\perp}}
{b_{3,\perp}^T b_{3,\perp}}.
\label{eq:T}
\end{equation}
When $\|b_{3,\perp}\|$ falls below a prescribed threshold, the thrust command is held at its nominal value and the cable-direction command is effectively treated as inactive in that direction. 

\paragraph{Attitude regulation}
The desired multirotor attitude is denoted by $R_d\in SO(3)$, with desired angular velocity $\Omega_d$ and acceleration $\dot\Omega_d$. The attitude and angular-velocity errors are
\begin{equation}
    e_R
    =
    \frac{1}{2}
    \left(
        R_d^T R - R^T R_d
    \right)^\vee ,
    \qquad
    e_\Omega
    =
    \Omega - R^T R_d \Omega_d .
\end{equation}
The desired body angular acceleration is
\begin{equation}
    \dot\Omega_d^\ast
    =
    -K_R e_R
    -
    K_\Omega e_\Omega
    -
    \widehat{\Omega}R^TR_d\Omega_d
    +
    R^TR_d\dot\Omega_d ,
    \label{eq:Omega_des_star}
\end{equation}
where $K_R$ and $K_\Omega$ are positive definite gain matrices. The commanded body moment is
\begin{equation}
    M
    =
    B_{RR}\dot\Omega_d^\ast
    +
    B_{Rs}\dot\omega_{s,d}
    +
    h_R.
    \label{eq:M}
\end{equation}

The multirotor input ~\eqref{eq:input} is therefore formed by combining the thrust command in ~\eqref{eq:T} and the body-moment command in ~\eqref{eq:M}.
Depending on the low-level flight controller interface, this command is saturated according to the admissible range.

\subsection{Humanoid Upper-Body Control}

The humanoid upper body is controlled as the endpoint interaction module. Its motion is not used as a primary actuator for swing suppression; instead, the arms, hands, and head track reference commands for manipulation and viewpoint control.

Let $q_a$ denote the joint variables of one arm and $x_e$ the corresponding end-effector pose. Given a desired end-effector reference $x_{e,d}$ generated by the teleoperation interface, the arm reference velocity is computed through a damped weighted inverse-kinematics law,
\begin{equation}
    \dot q_{a,d}
    =
    J_a^{\dagger_W}(q_a)
    K_a
    \left(
        x_{e,d}-x_e
    \right),
    \label{eq:arm_ik}
\end{equation}
where $J_a(q_a)$ is the arm Jacobian, $K_a$ is a positive definite gain matrix, and $J_a^{\dagger_W}$ denotes the weighted damped pseudo-inverse. The joint reference is obtained by discrete-time integration of~\eqref{eq:arm_ik} and is sent to the low-level arm drivers. Gravity compensation is included at the arm-control level to reduce steady-state tracking error during manipulation.

The head is controlled kinematically by mapping the desired head orientation to the two actuated neck joints. The hands are commanded through scalar closure references, which are sent to the soft-hand drivers.

\subsection{Control Integration and Teleoperation}

The operator commands the system through a VR-based teleoperation interface. The interface provides first-person visual feedback from the head-mounted binocular camera, tracks the operator head motion for camera control, and uses two handheld controllers to generate crane, multirotor, arm, and hand references.

\begin{figure}[h]
    \centering
    \includegraphics[width=1.0\linewidth]{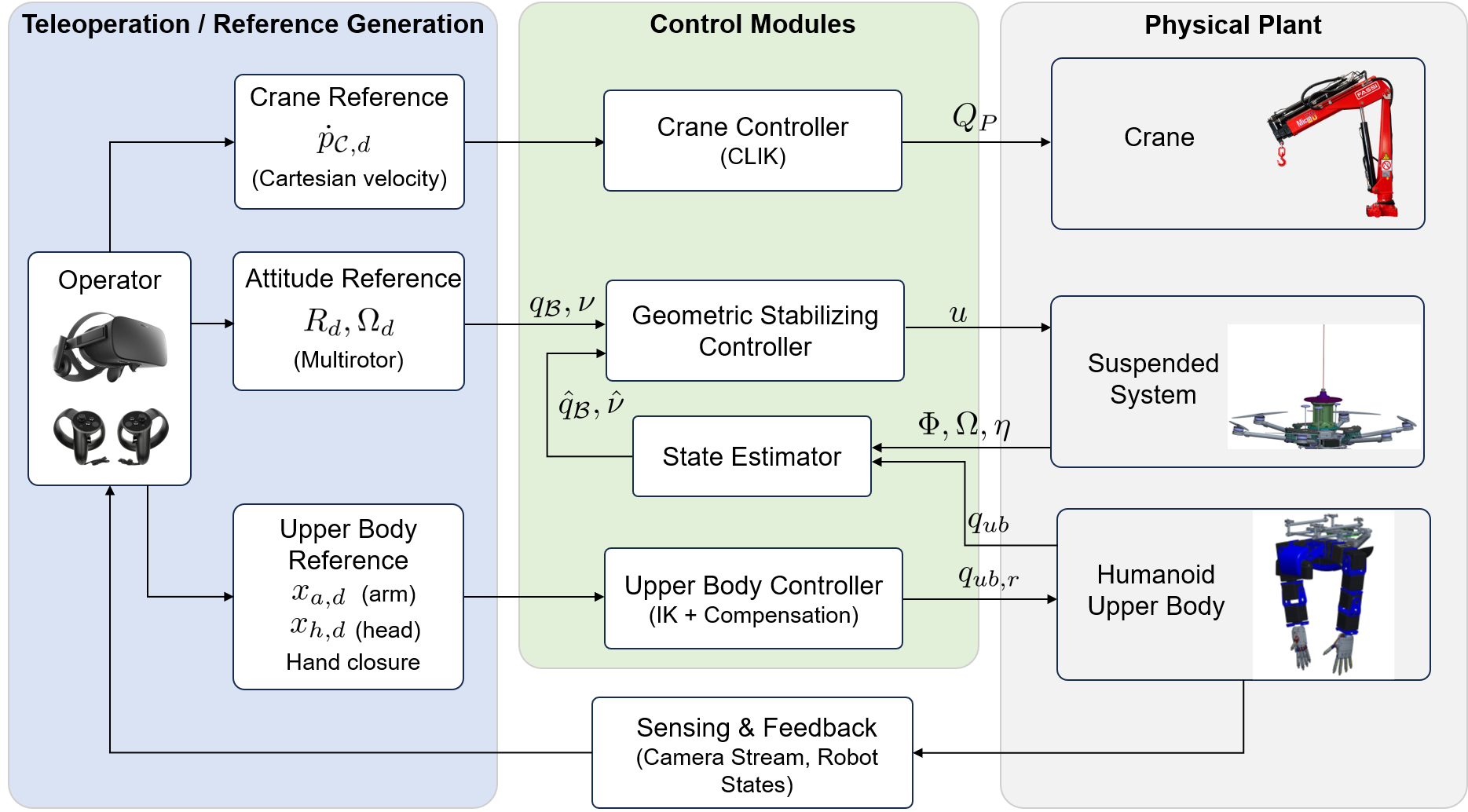}
    \caption{
    Integrated teleoperation and control architecture of the proposed crane-suspended aerial manipulation system. Operator commands are converted into crane, multirotor, and humanoid upper-body references. These references are processed by the crane controller, suspended-body controller, and upper-body controller described in Sec.~\ref{sec:control}, while onboard sensing and visual feedback support state estimation and remote operation.
    }
    \label{fig:control_architecture}
\end{figure}

The crane is commanded through a Cartesian suspension-point velocity $\dot p_{\mathcal C,d}$ which is sent to the controller in~\eqref{eq:crane_clik}. 
The suspended-body references are handled separately from the crane motion. The desired references $s_d, \dot\omega_{s,d}, R_d,\Omega_d,\dot\Omega_d$ are given by the operator or a task-level planner. 
For example, the yaw adjustment can be generated from handheld-controller inputs and passed to the attitude controller in Sec.~\ref{sec:suspended_body_control}.
The humanoid upper-body references are generated from the VR interface. The handheld controller poses are mapped from the VR frame to the robot task frame, scaled, and constrained within the arm workspace before generating the desired arm end-effector references $x_{e,d}$ used in~\eqref{eq:arm_ik}. The operator head motion provides the desired head orientation, allowing the binocular camera viewpoint to follow the operator's gaze. The controller trigger inputs are mapped to the scalar closure commands of the corresponding soft hands.
The general teleoperation and control architecture is shown in Fig.\ref{fig:control_architecture}.

%% file: section/7_experiment.tex
\section{Experiments}
\label{sec:experiments}

This section evaluates the proposed crane-suspended aerial manipulation system in two ways. 
First, the suspended-body controller is evaluated through zero-reference oscillation-damping tests under external disturbance and crane motion, followed by steady-state tracking at a fixed nonzero cable-direction and body-attitude reference. Second, the integrated platform is demonstrated in four representative teleoperated manipulation tasks.

\subsection{Experimental Setup}

\begin{figure}[t]
    \centering
    \includegraphics[width=0.95\linewidth]{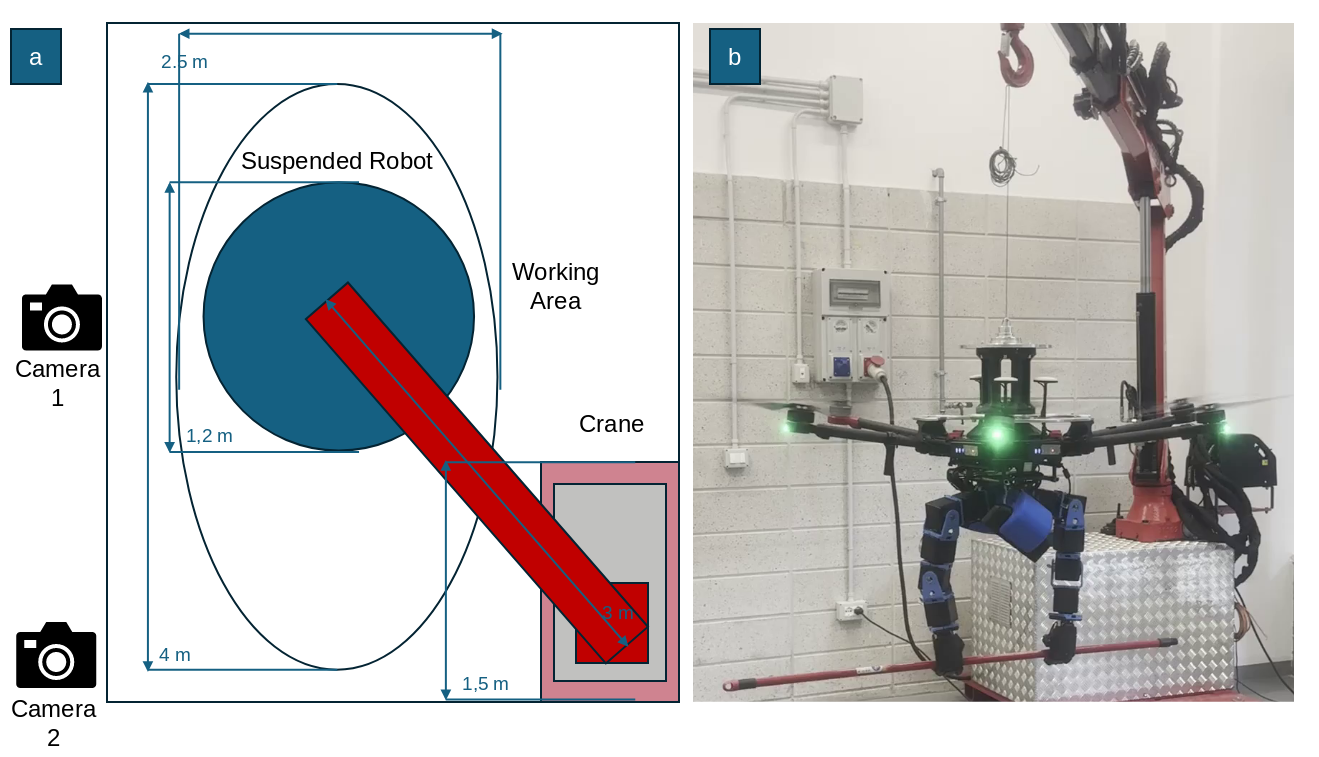}
    \caption{Experimental setup and workspace. The left panel shows the top-view layout and designed workspace. The right panel shows the Fassi M20 crane and suspended endpoint robot.}
    \label{fig:experiment_setup}
\end{figure}

All experiments are performed with the endpoint robot suspended from the Fassi M20 crane through a single cable, using the system configuration described in Section~\ref{sec:system_composition} and the control architecture presented in Section~\ref{sec:control}.
The tether-mounted IMU provides cable-angle measurements, while the multirotor onboard sensors provide body attitude and angular velocity. No external motion-capture system is used. The external cameras in Fig.~\ref{fig:experiment_setup} are used only for video recording and monitoring.






Modeling parameters are obtained through measurement and CAD estimation, while control parameters are selected and adjusted empirically.
The principal model and controller parameters are summarized in Table~\ref{tab:experimental_parameters}. 
The total endpoint-robot mass is treated as constant, whereas the center-of-mass offset $c(q_{ub})$ and inertia matrix $I(q_{ub})$ are computed online from the robot model and the measured upper-body joint configuration. 
The suspended-body controller and EKF run at $50~\mathrm{Hz}$ and $100~\mathrm{Hz}$, respectively.

\begin{table}[t]
    \caption{Principal model and controller parameters used in the experiments.}
    \label{tab:experimental_parameters}
    \centering
    \setlength{\tabcolsep}{4pt}
    \begin{tabular}{lll}
        \toprule
        Parameter & Symbol & Value\\
        \midrule
        Endpoint-robot mass
            & $m$ & $23.43~\mathrm{kg}$\\
        Cable length
            & $l$ & $1.05~\mathrm{m}$\\
        Attachment offset
            & $b$ & $0.35~\mathrm{m}$\\
        Gravitational acceleration
            & $g$ & $9.81~\mathrm{m/s^2}$\\
        Cable proportional gain
            & $k_s$ & $5.20$\\
        Cable derivative gain
            & $k_{\omega_s}$ & $0.91$\\
        Attitude proportional gain
            & $K_R$ & $225I_3$\\
        Attitude derivative gain
            & $K_\Omega$ & $27I_3$\\
        \bottomrule
    \end{tabular}
\end{table}

In the teleoperated experiments, the normalized Oculus thumbstick inputs give the Cartesian crane velocity and endpoint yaw-rate commands through fixed scaling gains. The crane command is sent to the Cartesian controller in~\eqref{eq:crane_clik}, while the yaw-rate command is integrated to obtain the endpoint yaw reference.

Unless otherwise stated, the desired cable direction is the vertical equilibrium direction, $s_d=-e_3$. The desired roll and pitch angles are set to zero, while the desired yaw angle is either fixed or obtained by integrating the operator yaw-rate command:
\begin{equation}
R_d = R_z(\psi_d),
\qquad
\Omega_d = 0,
\qquad
\dot\Omega_d = 0 .
\end{equation}

\subsection{Stabilizing Control Validation}
\label{subsec:swing_validation}

The stabilizing-control validation considers two conditions. The first evaluates oscillation attenuation and attitude regulation about the nominal vertical cable direction and zero body attitude, including slow crane motion. The second evaluates steady-state regulation at one fixed nonzero cable-direction and body-attitude reference. The humanoid upper-body configuration remains fixed in both tests.

For both operating conditions, the measured cable direction is reconstructed from the cable coordinates as
\begin{equation}
s(\alpha,\beta) = R_y(\alpha)R_x(\beta)(-e_3).
\end{equation}

The tracking performance is evaluated using the geometric cable-direction error, the body-tilt error, and the yaw error:
\begin{equation}
\begin{aligned}
\theta_s
&=
\arccos\left(s_d^Ts\right),\\
e_{\theta_{\mathrm{tilt}}}
&=
\arccos\left[
\left(R_de_3\right)^T
\left(Re_3\right)
\right],\\
e_\psi
&=
\operatorname{wrap}_{[-\pi,\pi)}
\left(
\psi-\psi_d
\right).
\end{aligned}
\label{eq:geometric_errors}
\end{equation}
The body-tilt error measures the alignment of the measured and desired body $z$ axes and is insensitive to rotation about this axis; the remaining heading error is therefore evaluated separately through $e_\psi$.

\subsubsection{Zero-Reference Oscillation Damping}
\begin{figure}[t]
\centering
\includegraphics[width=0.98\linewidth]{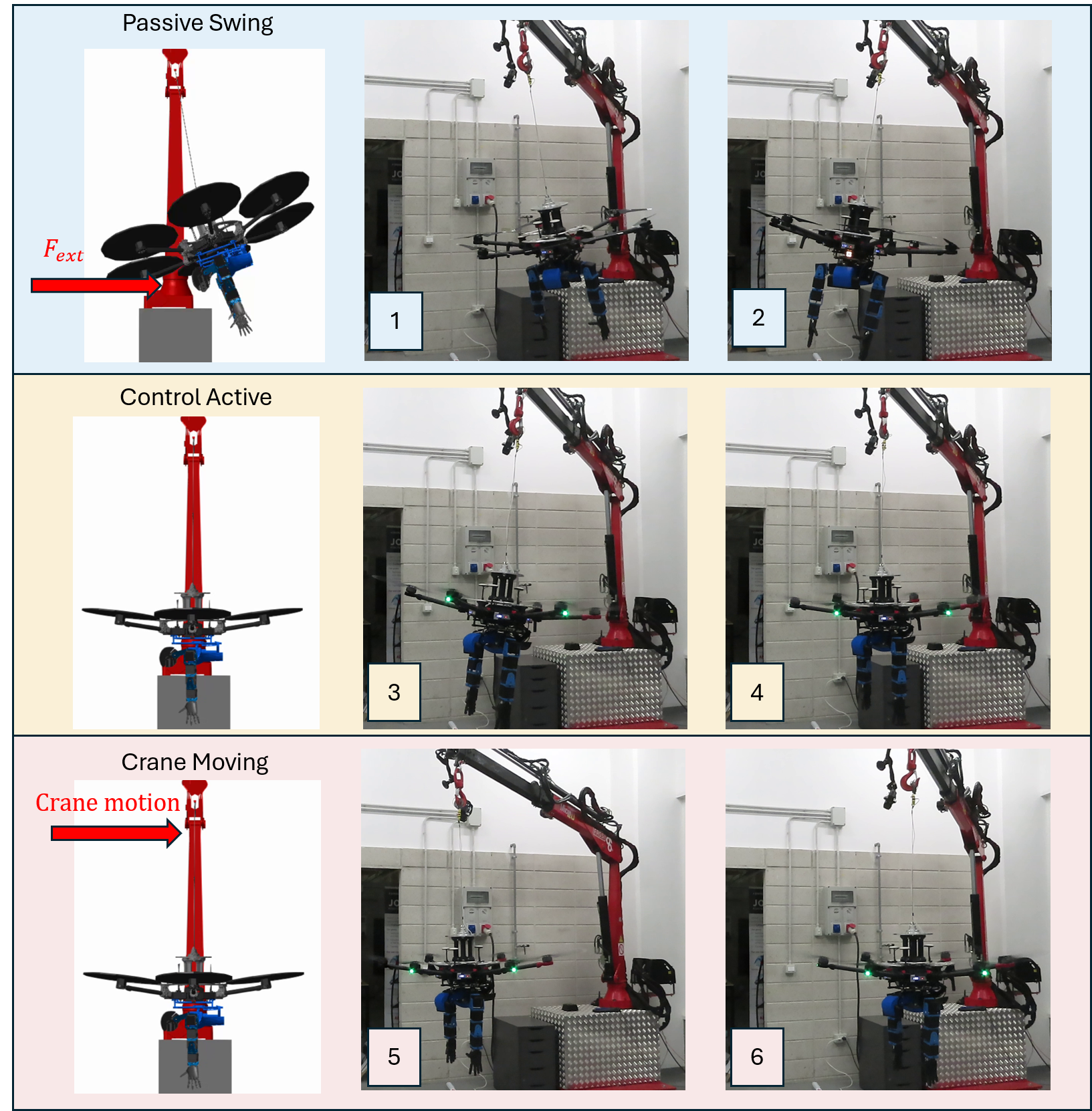}
\caption{Zero-reference stabilizing-control experiment. The sequence shows passive swing, controller activation, oscillation damping, and subsequent crane motion.}
\label{fig:swing_sequence}
\end{figure}

In the zero-reference experiment, the endpoint robot is first manually disturbed with the multirotor inactive. After multirotor initialization and heading alignment, the stabilizing controller is activated. The crane is then moved while the controller remains active to evaluate the response to suspension-point motion, as shown in Fig.~\ref{fig:swing_sequence}.

\begin{figure}[t]
\centering
\includegraphics[width=0.98\linewidth]{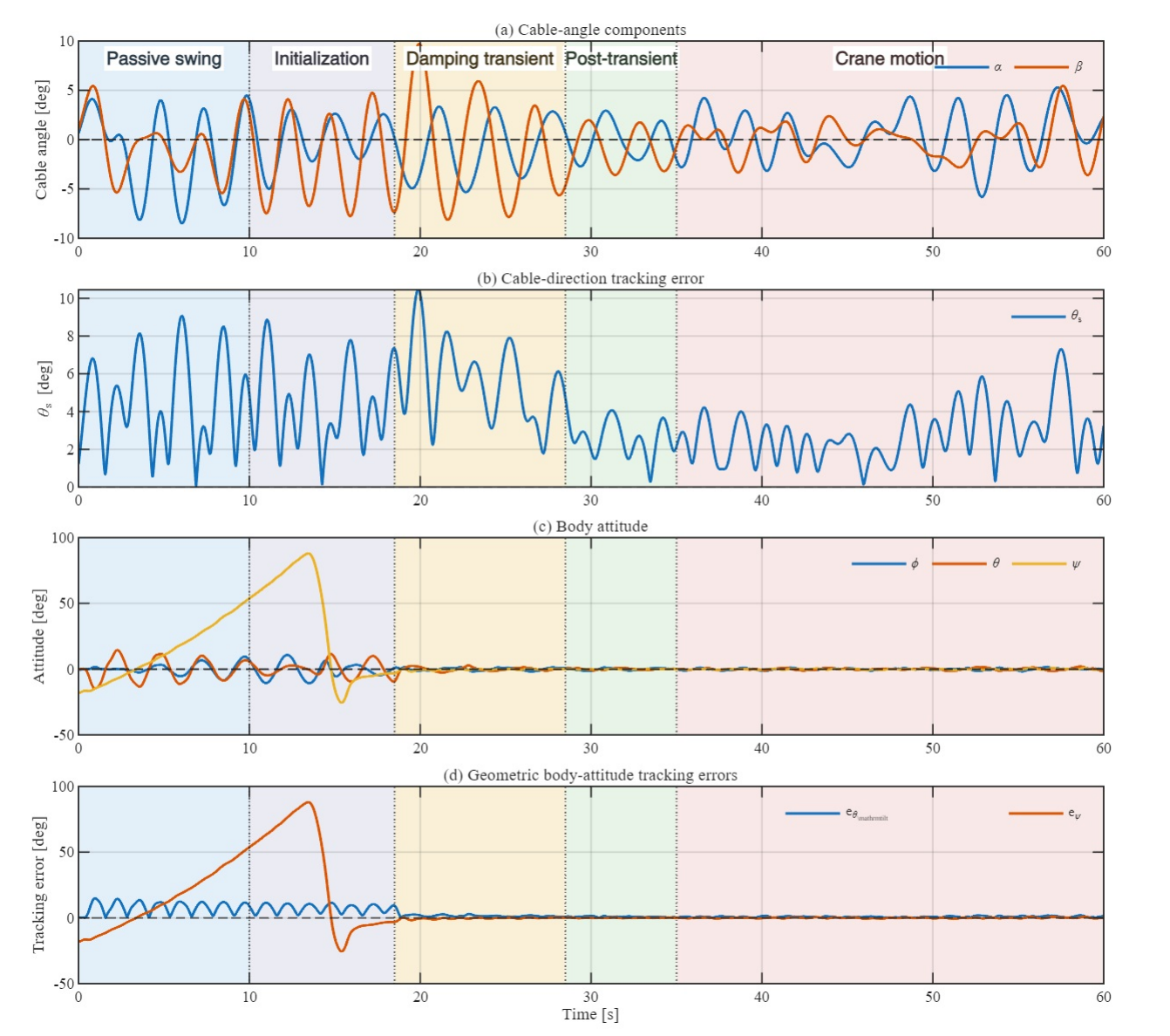}
\caption{Measured response during the zero-reference experiment. The shaded regions indicate passive swing, initialization, damping transient, post-transient damping, and crane motion. }
\label{fig:swing_response}
\end{figure}

The recorded interval is divided into five stages: passive swing $0\text{--}10,\mathrm{s}$, initialization $10\text{--}18.5,\mathrm{s}$, damping transient $18.5\text{--}28.5,\mathrm{s}$, post-transient damping $28.5\text{--}35,\mathrm{s}$, and crane motion $35\text{--}60,\mathrm{s}$. During crane motion, the nominal crane-tip speed is $0.2~\mathrm{m/s}$. Figure~\ref{fig:swing_response} shows the cable coordinates, geometric cable-direction error, measured body attitude, and geometric body-attitude errors. The initialization stage produces a large yaw excursion because the vehicle heading is deliberately aligned before activation of the controller. 

Table~\ref{tab:swing_metrics} reports the RMS errors in each stage. After the first $10~\mathrm{s}$ of active damping, the RMS cable-direction error decreases from $5.10^\circ$ during passive swing to $2.72^\circ$ during post-transient damping, corresponding to a $46.7\%$ reduction. 
The RMS body-tilt and yaw errors decrease from $8.99^\circ$ and $24.78^\circ$ to $0.93^\circ$ and $0.16^\circ$, respectively. 
During crane motion, the RMS cable-direction, body-tilt, and yaw errors remain $3.05^\circ$, $0.98^\circ$, and $0.29^\circ$, respectively.

\begin{table}[t]
\centering
\caption{Phase-by-phase RMS performance metrics for the zero-reference experiment.}
\label{tab:swing_metrics}
\setlength{\tabcolsep}{4.5pt}
\begin{tabular}{lccc}
\hline
Phase &
$(\theta_s)_{\mathrm{RMS}}$ &
$(e_{\theta_{\mathrm{tilt}}})_{\mathrm{RMS}}$ &
$(e_\psi)_{\mathrm{RMS}}$ \\
& [deg] & [deg] & [deg] \\
\hline
Passive swing
& 5.10 & 8.99 & 24.78 \\
Initialization$^{1}$
& 4.92 & 7.76 & 52.74 \\
Damping transient
& 5.97 & 1.95 & 0.66 \\
Post-transient damping$^{2}$
& 2.72 & 0.93 & 0.16 \\
Crane motion
& 3.05 & 0.98 & 0.29 \\
\hline
\end{tabular}

\vspace{1mm}
\parbox{0.96\linewidth}{\footnotesize
$^{1}$Initialization includes motor startup and heading alignment and is not used as a closed-loop performance measure.
$^{2}$The post-transient damping stage begins $10~\mathrm{s}$ after controller activation and continues until the onset of crane motion. }

\end{table}

\subsubsection{Nonzero-Reference Steady-State Tracking}
\label{subsubsec:nonzero_reference}

\begin{figure}[t]
\centering
\includegraphics[width=0.98\linewidth]{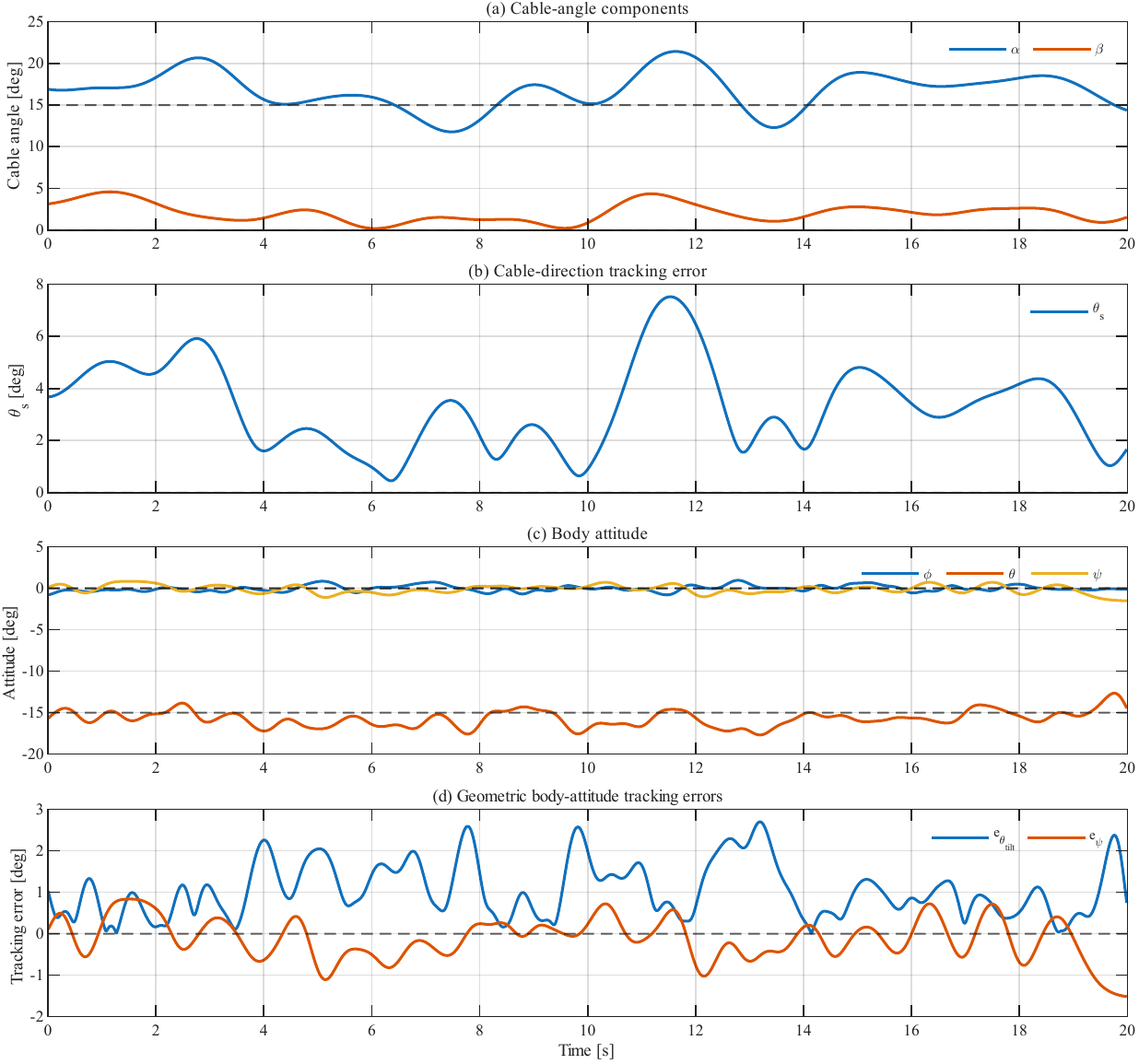}
\caption{Measured response during nonzero-reference steady-state tracking. The four panels show the cable coordinates and their references, the geometric cable-direction error $\theta_s$, the body Euler angles and their references, and the geometric body-tilt and yaw errors. }
\label{fig:tilting_response}
\end{figure}

A second experiment evaluates steady-state regulation under a fixed inclined cable-direction reference and a nonzero body-attitude reference.  The desired cable direction is specified as $
\alpha_d=15^\circ,
\beta_d=0^\circ,$
and the desired body attitude is
$
\phi_d=0^\circ,
\theta_d=-15^\circ,
\psi_d=0^\circ.
$ The crane suspension point remains stationary, and a $20~\mathrm{s}$ interval is used for steady-state evaluation, as shown in Figure~\ref{fig:tilting_response}.

Table~\ref{tab:nonzero_reference_metrics} summarizes the tracking errors. The RMS cable-direction error is $3.67^\circ$, while the RMS body-tilt and yaw errors are $1.24^\circ$ and $0.51^\circ$, respectively. 

These results demonstrate steady-state regulation of a fixed inclined cable direction and nonzero body attitude with bounded tracking errors. Because the suspension point remains stationary and the references are constant, this experiment evaluates regulation at one prescribed nonzero configuration rather than dynamic reference transitions or crane-motion tracking under inclined references.

\begin{table}[t]
\centering
\caption{Steady-state tracking errors under nonzero references.}
\label{tab:nonzero_reference_metrics}
\setlength{\tabcolsep}{5.0pt}
\begin{tabular}{lccc}
\hline
Quantity &
Mean absolute error &
RMS error &
Peak absolute error \\
& [deg] & [deg] & [deg] \\
\hline
$\theta_s$
& 3.30 & 3.67 & 7.52 \\
$e_{\theta_{\mathrm{tilt}}}$
& 1.05 & 1.24 & 2.70 \\
$e_\psi$
& 0.41 & 0.51 & 1.52 \\
\hline
\end{tabular}
\end{table}

\subsection{Teleoperated Manipulation Demonstrations}
\label{subsec:task_validation}

The second set of experiments demonstrates the integrated teleoperated manipulation capability of the system. 
The tasks represent endpoint operations relevant to construction, infrastructure maintenance, and disaster response, where a crane provides large-scale access but local dexterous manipulation remains necessary. 
The tasks involve object retrieval and placement, vertical extract and insert, bimanual placement of an elongated object on separated supports, and horizontal insertion through a constrained passage. 
In all tasks, the crane is commanded through the Cartesian teleoperation interface, the multirotor stabilizes the suspended endpoint robot, and the humanoid upper body performs the local manipulation. 
Table~\ref{tab:teleop_tasks} reports the main geometric task-scale quantities.
All teleoperated tasks were completed successfully within at most three trials. The image sequences shown below correspond to representative successful executions.





\begin{table}[t]
\centering
\caption{Task-scale quantities for the teleoperated demonstrations. \(D\), \(H\), and \(L\) denote diameter, height, and length.}
\label{tab:teleop_tasks}
\footnotesize
\setlength{\tabcolsep}{3.5pt}

\begin{tabular}{
    >{\raggedright\arraybackslash}p{0.28\linewidth}
    >{\raggedright\arraybackslash}p{0.47\linewidth}
    >{\raggedright\arraybackslash}p{0.18\linewidth}
}
\hline
Task & Task geometry  \\
\hline

Bucket pick and place &
Bucket \(D = 22~\mathrm{cm}, H = 22.5~\mathrm{cm}\)\newline
Ring \(D = 25~\mathrm{cm}, H = 17~\mathrm{cm}\)  \\
\hline
Rod extract and insert &
Rod \(D = 3.2~\mathrm{cm}, L = 40~\mathrm{cm}\)\newline
Hole \(D = 4~\mathrm{cm}, H = 22.5~\mathrm{cm}\) \\
\hline
Bimanual bar pick and place &
Bar \(D = 1.6~\mathrm{cm}, L = 120~\mathrm{cm}\)\newline
V-support spacing \(100~\mathrm{cm}\) \\
\hline
Horizontal rod insert &
Rod \(D = 1.6~\mathrm{cm}, L = 120~\mathrm{cm}\)\newline
Passage \(D = 2.5~\mathrm{cm}\) \\

\hline
\end{tabular}
\end{table}

\subsubsection{Bucket Pick and Place}
\begin{figure}[t]
    \centering
    \includegraphics[width=0.95\linewidth]{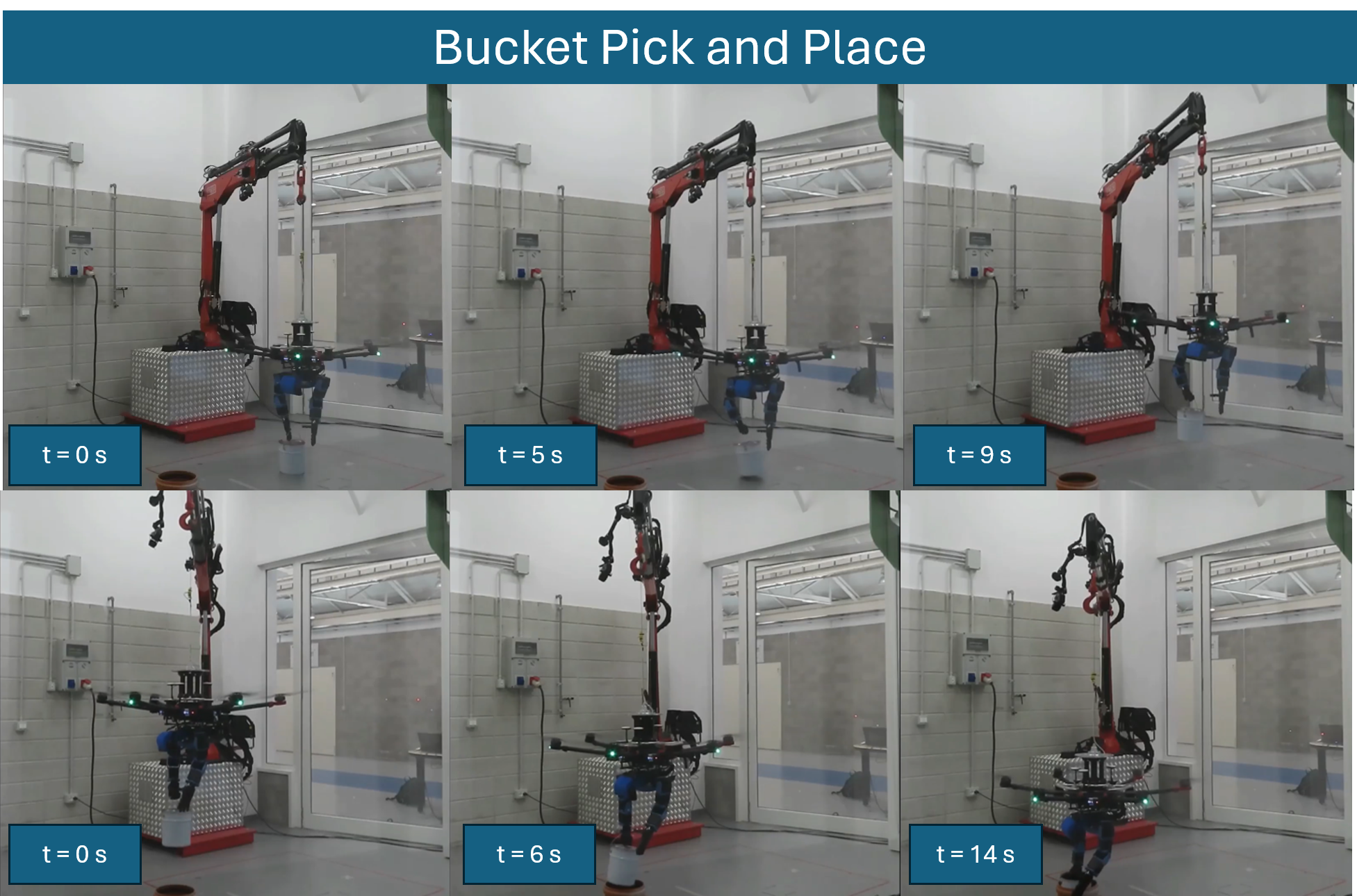}
    \caption{Bucket pick-and-place task. The robot grasps a metal bucket, transports it using crane motion, and places it into a ring-shaped container.}
    \label{fig:bucket_task}
\end{figure}

The first task evaluates object retrieval, transport, and placement. The robot grasps a metal bucket from the ground, lifts it, moves forward by commanding the crane, and releases it inside the target ring-shaped container, as shown in Fig.~\ref{fig:bucket_task}. The task combines crane-scale transport with local grasp-and-release manipulation by the humanoid upper body.

\subsubsection{Rod Extract and Insert}
\begin{figure}[t]
    \centering
    \includegraphics[width=0.95\linewidth]{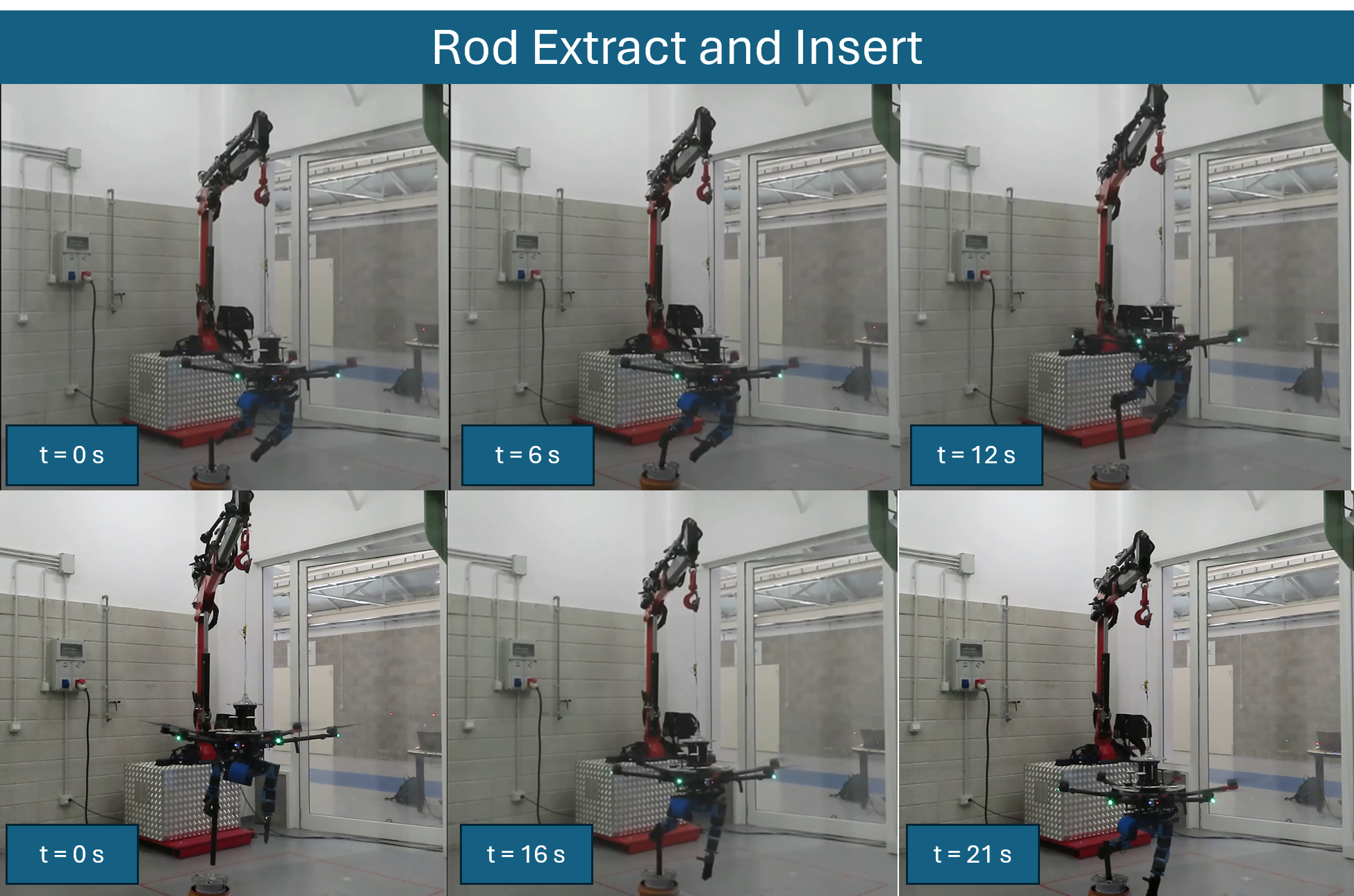}
    \caption{Rod extract and insert task. The robot extracts a vertical rod from a cylindrical structure, lift it and inserts it into the same opening.}
    \label{fig:rod_insertion_task}
\end{figure}

The second task evaluates vertical extract and insert under geometric constraint. A rod is initially inserted into a cylindrical structure with an upper opening on its surface. The robot grasps the rod with the soft hand, extracts it vertically, aligns it again with the opening, and inserts it, as shown in Fig.~\ref{fig:rod_insertion_task}. The task demonstrates constrained manipulation with limited clearance.

\subsubsection{Bimanual Bar Pick and Place}

\begin{figure}[t]
    \centering
    \includegraphics[width=0.95\linewidth]{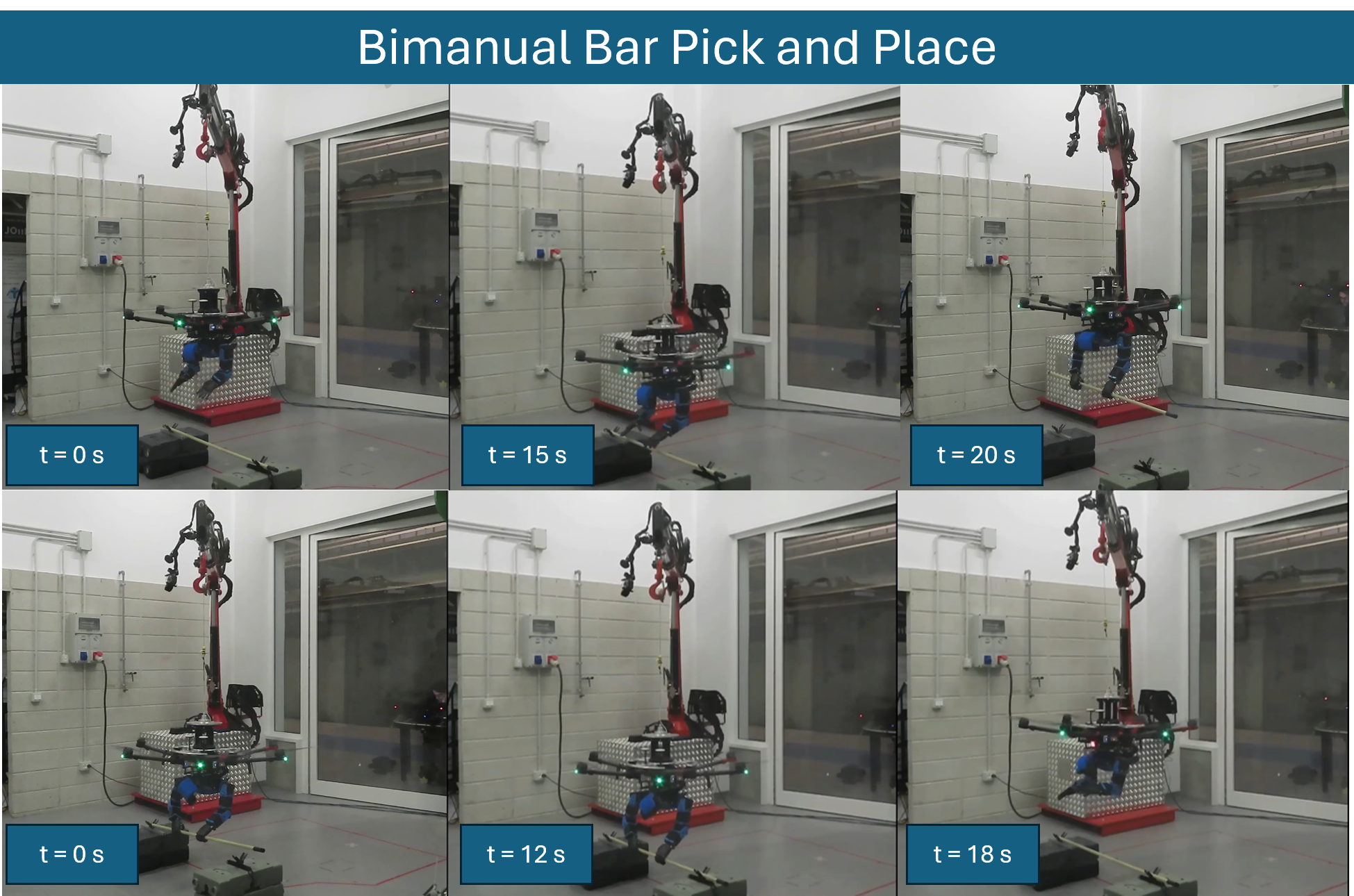}
    \caption{Bimanual bar placement task. The robot grasps an elongated bar with both hands, lifts it, and places it back onto two V-shaped supports.}
    \label{fig:bar_task}
\end{figure}

The third task evaluates bimanual manipulation and alignment on two separated V-shaped supports. This task represents a typical construction-site operation in which a bar, pipe, beam, or reinforcing element must be lifted and placed onto support fixtures.
The robot grasps an elongated bar with both hands, lifts it from the supports, and lowers it back into place, as shown in Fig.~\ref{fig:bar_task}. 
Since the two ends of the bar must be placed on spatially separated supports, the task requires coordinated arm motion, crane positioning, and endpoint stabilization. During the execution, owing to the limited field of view, only one end is initially brought into contact. The operator then redirects the viewpoint toward the second support and adjusts the bar orientation until the other end is also seated.

\subsubsection{Bimanual Horizontal Rod Insert through a Modular Block Assembly}
\label{subsubsec:horizontal_rod_insertion_3}
The fourth task evaluates coordinated bimanual manipulation and horizontal insertion through a constrained passage. The target structure is assembled from rectangular blocks whose aligned semicylindrical grooves form a horizontal cylindrical passage. 
This task emulates construction and infrastructure maintenance operations in which an elongated component must be inserted through aligned openings in modular or prefabricated structures, such as connecting rods, alignment pins, pipes, conduits, or inspection probes. Unlike the vertical rod-insertion task, the horizontal insertion is not assisted by gravity and requires the rod position and orientation to remain aligned with the cylindrical passage throughout the insertion.

\begin{figure}[t]
    \centering
    \includegraphics[width=0.95\linewidth]{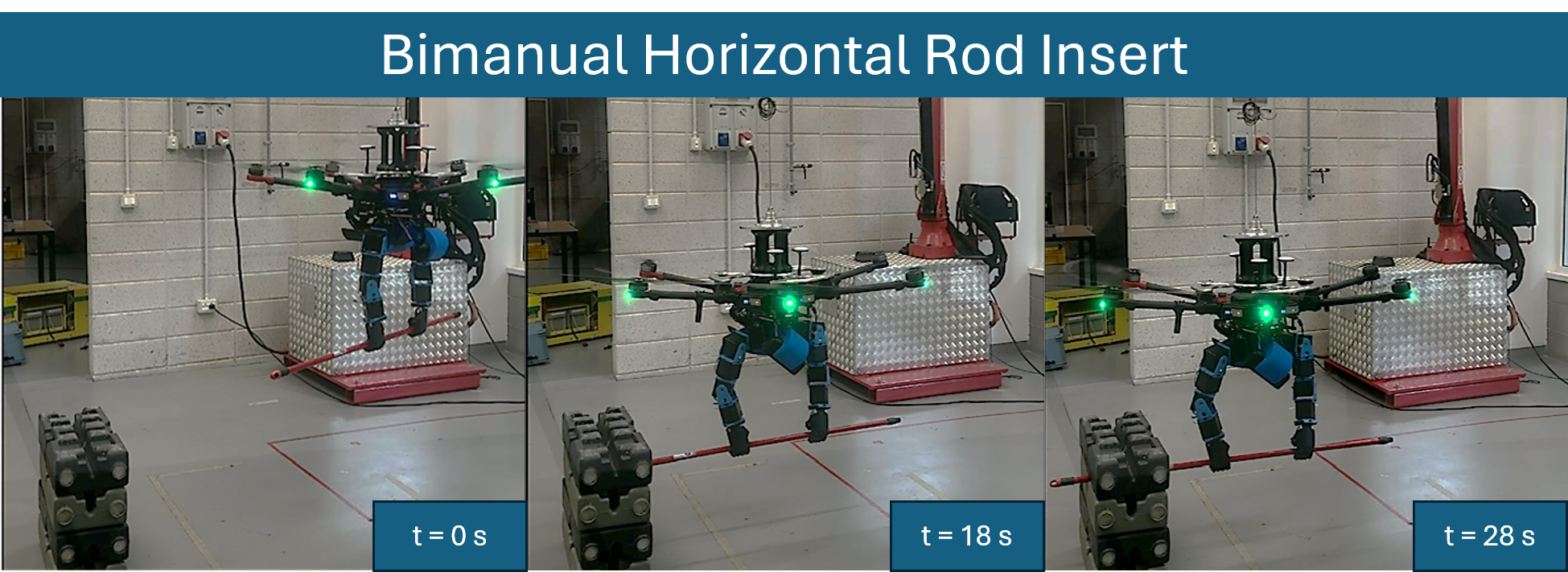}
    \caption{Bimanual horizontal rod insert through a modular block assembly. The robot aligns the elongated rod with the cylindrical passage and inserts it by coordinating arm motion with forward crane motion.}
    \label{fig:horizontal_rod_insertion}
\end{figure}

The robot grasps the rod with both hands, aligns it with the passage, and inserts it by coordinating local arm corrections with slow forward crane motion, as shown in Fig.~\ref{fig:horizontal_rod_insertion}. Because the manipulated object is elongated, small angular deviations can produce large tip-position errors. This task therefore requires continuous coordination among bimanual manipulation, crane translation, and multirotor stabilization.

\subsection{Discussion}

The experiments demonstrate three complementary capabilities of the proposed system. The zero-reference stabilizing-control experiment shows that the multirotor can attenuate externally induced cable oscillations and maintain small body-attitude errors during both stationary suspension and slow crane repositioning. 
The nonzero-reference experiment shows bounded regulation around one prescribed inclined cable direction and endpoint attitude. 
The teleoperated demonstrations show that the integrated crane, multirotor, and humanoid upper body can perform representative endpoint interactions involving object transport, constrained extract and insert, bimanual placement on separated supports, and horizontal insertion through a constrained passage.

The experiments also reveal several limitations of the current system.  
The cable is modeled as taut, massless, and inextensible; in practice, cable elasticity, distributed mass, and unmodeled crane-tip motion may contribute to residual oscillations and steady-state tracking errors. 
The upper-body dynamics are represented through configuration-dependent center-of-mass and inertia updates, while joint and actuator dynamics, including the elasticity of the variable-stiffness arms, are neglected. A fully coupled model of the cable, multirotor, and humanoid upper body remains a subject for future work.
The controller regulates cable oscillation and endpoint attitude but does not explicitly regulate contact forces during manipulation. Consequently, interaction forces are mainly governed by the mechanical compliance of the upper body and the operator's commands. 
The validation considers the nominal zero-reference configuration and one fixed nonzero reference. In both cases, the desired cable direction and body attitude are prescribed in advance and remain constant during the corresponding validation intervals. 
Online selection of task-dependent reference configurations or the regulation of interaction forces during contact will be studied in future work.
Task accuracy and completion time depend on the operator's visual feedback, viewpoint selection, and teleoperation skill. In particular, restricted visibility may require sequential rather than simultaneous alignment, as observed in the bimanual bar-placement task.

%% file: section/8_conclusion.tex
\section{Conclusion}
\label{sec:conclusion}
This paper presented a crane-suspended endpoint robot that augments an industrial crane with active local stabilization and humanoid bimanual manipulation. 
The architecture separates crane-based load support and global positioning from multirotor stabilization and humanoid physical interaction. A platform-specific modeling, estimation, and control framework was implemented without relying on external motion-capture infrastructure.

Full-scale experiments with a Fassi M20 crane evaluated the proposed system through quantitative stabilization tests and teleoperated manipulation demonstrations. 
In the zero-reference experiment, after the initial closed-loop transient, the RMS cable-direction error decreased from $5.10^\circ$ during passive swing to $2.72^\circ$ during post-transient damping. During crane motion, the RMS cable-direction error remained $3.05^\circ$. 
In the fixed nonzero-reference experiment, the RMS cable-direction, body-tilt, and yaw errors were $3.67^\circ$, $1.24^\circ$, and $0.51^\circ$, respectively. The teleoperated demonstrations further showed that the integrated system can perform representative endpoint tasks involving object transport, constrained extraction and reinsertion, bimanual placement, and horizontal insertion.

The current validation considers a nominal zero-reference configuration and one fixed inclined reference, with cable-direction and body-attitude references prescribed in advance. The system does not yet address online task-dependent reference generation or explicit contact-force regulation, and the suspended-body model represents the humanoid upper body through configuration-dependent center-of-mass and inertia updates rather than full joint and actuator dynamics. Future work will address feasible reference generation, contact-aware control, improved viewpoint management, and shared autonomy to increase manipulation accuracy and reduce operator workload.




